\documentclass[pdflatex,sn-nature]{sn-jnl}%

\usepackage{graphicx}%
\usepackage{multirow}%
\usepackage{amsmath,amssymb,amsfonts}%
\usepackage{xcolor}%
\usepackage{colortbl}%
\usepackage{array}%
\usepackage{booktabs}%
\usepackage{textcomp}%
\usepackage{placeins}%
\usepackage{pifont}%

\newcommand{\modelname}{3D-DiFocuser}

\newcommand{\venue}[1]{\,{\tiny(#1)}}
\newcommand{\venuestack}[2]{\shortstack{#1\\[-1pt]{\tiny #2}}}

\newcolumntype{P}[1]{>{\raggedright\arraybackslash}p{#1}}

\makeatletter
\providecommand\@LN@col[1]{}
\providecommand\@LN[2]{}
\makeatother

\begin{document}

\title[Learning to localize and verify CT findings]{Learning to localize and verify CT findings from radiology reports}

\author*[1]{\fnm{Haozhe} \sur{Luo}}\email{haozhe.luo@unibe.ch}
\equalcont{These authors contributed equally to this work.}
\author[2]{\fnm{Ziyu} \sur{Zhou}}
\equalcont{These authors contributed equally to this work.}
\author[3]{\fnm{Mengfan} \sur{Li}}
\equalcont{These authors contributed equally to this work.}
\author[10]{\fnm{Panagiotis} \sur{Grigoropoulos}}
\author[4,7]{\fnm{Zijun} \sur{Sun}}
\equalcont{These authors contributed equally to this work.}
\author[1]{\fnm{Erika} \sur{Spada}}
\author[1]{\fnm{Shelley Zixin} \sur{Shu}}
\author[5]{\fnm{Ming} \sur{Hou}}
\author[3]{\fnm{Yuhan} \sur{Zhang}}
\author[3]{\fnm{Kuntao} \sur{Chen}}
\author[6]{\fnm{Liqing} \sur{Li}}
\author[8]{\fnm{Zhenan} \sur{He}}
\author[10]{\fnm{Vasilis} \sur{Koutoulidis}}
\author[9]{\fnm{Alexander} \sur{P\"ollinger}}
\author[1]{\fnm{Mauricio} \sur{Reyes}}

\affil*[1]{\orgdiv{ARTORG Center for Biomedical Engineering Research}, \orgname{University of Bern}, \orgaddress{\city{Bern}, \country{Switzerland}}}
\affil[2]{\orgname{Shanghai Jiao Tong University}, \orgaddress{\city{Shanghai}, \country{China}}}
\affil[3]{\orgdiv{Medical Imaging AI Laboratory}, \orgname{Zhuhai Campus of Zunyi Medical University}, \orgaddress{\city{Zhuhai}, \state{Guangdong}, \country{China}}}
\affil[4]{\orgdiv{Faculty of Medicine}, \orgname{University of Zurich}, \orgaddress{\city{Zurich}, \country{Switzerland}}}
\affil[5]{\orgdiv{Department of Cardiovascular Surgery}, \orgname{West China Hospital, Sichuan University}, \orgaddress{\city{Chengdu}, \postcode{610041}, \state{Sichuan}, \country{China}}}
\affil[6]{\orgdiv{Department of Radiation Oncology}, \orgname{Guangxi Medical University Cancer Hospital}, \orgaddress{\city{Nanning}, \state{Guangxi}, \country{China}}}
\affil[7]{\orgdiv{Institute of Diagnostic Radiology}, \orgname{University Hospital Zurich}, \orgaddress{\city{Zurich}, \country{Switzerland}}}
\affil[8]{\orgdiv{College of Artificial Intelligence}, \orgname{Sichuan University}, \orgaddress{\city{Chengdu}, \state{Sichuan}, \country{China}}}
\affil[9]{\orgdiv{Department of Diagnostic, Interventional and Pediatric Radiology}, \orgname{Inselspital, Bern University Hospital, University of Bern}, \orgaddress{\city{Bern}, \country{Switzerland}}}
\affil[10]{\orgdiv{First Department of Radiology, School of Medicine}, \orgname{National and Kapodistrian University of Athens}, \orgaddress{\city{Athens}, \postcode{11528}, \country{Greece}}}

\abstract{Before radiologists can trust an AI reading of a chest CT, they need to see where the model finds each abnormality and whether its probabilities can be taken at face value. Current CT vision--language models pool the volume before reading the report, diluting small findings, and offer no evidence of their own. In \modelname{}, trained from radiology reports alone, each finding reads the complete 3D scan, and the decoder's attention is its evidence map. In a double-blind study, four radiologists and a trained clinician found the map helpful for locating the finding in 55.8\% of cases (95\% CI 49.3--61.9), against 5.2\% (3.2--7.4) for public models. In an independent cohort of 503 pre-operative CTs from a hospital unseen in training, the map peak fell in the tumour box for 66.77\% of the 331 evaluable patients (95\% CI 61.33--71.60), against 28.40\% (23.26--33.23) for the best public model. Without recalibration, its probabilities were the best calibrated on three chest datasets.}


\maketitle

\section{Introduction}\label{sec:intro}

A CT model that reports a finding becomes clinically usable only when it also answers four questions: which finding it reports, where in the volume it sees that finding, whether the region it points to actually drives the prediction, and whether its probability can be read at face value. Small findings make every one of these questions harder, because a nodule of a few millimetres occupies a tiny fraction of a volume of several hundred slices.

Vision--language pretraining (VLP) has made language a reusable interface for medical image recognition. CLIP-style alignment enables diagnosis from textual prompts \cite{radford2021learning,zhang2022contrastive,huang2021gloria}, while CT-CLIP, BrgSA, and Merlin extend image--report supervision to volumetric chest and abdominal CT \cite{hamamci2026generalist,lai2025brgsa,blankemeier2026merlin}. These methods demonstrate that paired text can organize clinically useful 3D representations. However, language is typically matched to a volume only after the visual features have been compressed into a single global embedding.

Such a global-first design is poorly matched to volumetric CT. Whole-volume image--report contrast neglects local associations between imaging regions and report descriptions, while recent 3D CT vision--language studies have similarly characterized global supervision as too coarse for precise intra-scan grounding \cite{shui2025fvlm,ging2026radfinder}. This limitation is especially relevant to subtle abnormalities: Merlin reports lower zero-shot performance for findings that require fine-grained visual cues than for coarse or salient findings \cite{blankemeier2026merlin}. A finding may occupy only a small subset of the volumetric tokens and remain identifiable through evidence distributed across adjacent slices, making both local sensitivity and cross-slice context important \cite{shui2025fvlm,ging2026radfinder}.

A natural alternative is to let each textual finding retrieve evidence directly from the complete 3D token grid before classification. Grounded volumetric models have shown the value of aligning text with localized organ- or lesion-level 3D features \cite{lin2024ctglip,huemann2026contextual}. Dense retrieval, however, exposes each query to substantial irrelevant context, to which standard attention may allocate excessive weight \cite{ye2025differential}. Effective volumetric interaction should therefore retain complete-grid access while suppressing responses shared across the paired attention maps.

Existing medical VLP methods differ mainly in what supervises the volume, not in when language enters. CLIP established contrastive image--text alignment \cite{radford2021learning}, which ConVIRT and GLoRIA adapted to paired radiographs and reports \cite{zhang2022contrastive,huang2021gloria}; subsequent methods incorporated biomedical knowledge, entity supervision, and report structure \cite{boecking2022making,wu2023medklip,zhang2023knowledge,phan2024decomposing}. Volumetric VLP extended these ideas to CT: CT-CLIP learns general-purpose representations from paired scans and reports \cite{hamamci2026generalist}; BrgSA aligns report- and disease-level semantics \cite{lai2025brgsa}; Merlin integrates abdominal CT, reports, and structured clinical data \cite{blankemeier2026merlin}; and F-VLM, SPECTRE, COLIPRI, and Pillar-0 explore fine-grained alignment, self-supervision, cross-modal scaling, and multi-task pretraining \cite{shui2025fvlm,claessens2026spectre,wald2026colipri,agrawal2025pillar0}. Despite differences in supervision, diagnosis is generally performed from a globally aggregated volume representation.

Finding-conditioned decoders exist in 2D but do not scale to volumes. KAD and MedKLIP use disease or entity semantics to attend to radiograph features \cite{zhang2023knowledge,wu2023medklip}, and CARZero applies bidirectional cross-attention to all image--report pairs before similarity scoring \cite{lai2024carzero}, requiring $B^2$ pairwise fusions per contrastive batch with cost that also scales with report length; extending such pair-conditioned fusion to thousands of volumetric tokens is computationally restrictive. In 3D, ConTEXTual Net 3D, CT-GLIP, RadFinder, and VoxTell learn localization from lesion annotations, grounded image--text pairs, mined snippet--slice correspondences, or segmentation supervision \cite{huemann2026contextual,lin2024ctglip,ging2026radfinder,rokuss2025voxtell}. Differential Transformer introduces paired attention-map subtraction in self-attention to suppress shared and irrelevant context \cite{ye2025differential}, and DiffCLIP extends this principle to the image and text encoders for global vision--language alignment \cite{hammoud2025diffclip}. Because attention weights alone are not necessarily reliable explanations \cite{jain2019attention,serrano2019attention}, an evidence map should be read from the interaction that constructs the scored representation and its faithfulness tested by intervention.

\modelname{} therefore belongs to the family of query decoders---per-disease queries as in KAD and MedKLIP \cite{zhang2023knowledge,wu2023medklip}, learned object or text queries as in DETR and Q-Former \cite{carion2020detr,li2023blip2}---and does not introduce the query-decoder paradigm itself. What it adds is the setting and the operator: one finding query reads the complete 3D token grid rather than pooled features or proposals, differential suppression removes responses shared across the paired attention maps, and the decoder's own attention is read out as a 3D evidence map, without the region supervision used by RadFinder, CT-GLIP, or VoxTell \cite{ging2026radfinder,lin2024ctglip,rokuss2025voxtell}.

Here we show that these four requirements can be met with supervision from radiology reports alone (Fig.~\ref{fig:overview}). In \modelname{}, each textual finding becomes a query that reads the complete 3D token grid before any pooling. A predictor shared across findings scores the resulting finding token, and the attention of the same decoder is the finding's 3D evidence map. Stacked dense differential cross-attention (DDCA) makes this possible: complete-grid access keeps small findings from being averaged away, and differential suppression removes responses shared across paired attention maps, which makes the map more accurate and more reproducible across training runs. We trained the main model, \modelname{}-HR, only on CT-RATE reports and their report-derived labels. Its evidence map places its peak inside the lesion box 2.7 times as often as that of the best public CT vision--language model, and its highest-ranked ten percent of cells reach about twice as many 5--10\,mm lesions as any public map. When the lesions annotated by radiologists are filled in, the score of the queried finding falls while the scores of the other findings do not, also for lesions of 5--10\,mm. This specificity exceeds that of every public model. In a double-blind study, four radiologists and a clinician trained in CT reading judged that its map helped them locate the finding for more than half of findings, against one in twenty for public maps, and preferred it in 276 of 285 decisive ratings. In an independent hospital, its map peak falls in the annotated tumour box for two of three patients, against fewer than one in three for the best public model.
Its probabilities have the lowest calibration error on three chest datasets without recalibration. Its diagnosis transfers to an independent clinical cohort from an unseen hospital and to four unseen public chest CT datasets, one of them from another country, and the same architecture trained on abdominal CT reports also leads abdominal diagnosis.

\section{Results}\label{sec:results}

\subsection{Study overview}

\modelname{} lets each reported finding read the whole CT volume before anything is pooled, and returns a probability together with a 3D map of where it read (Fig.~\ref{fig:method}a). A 3D vision transformer encodes the CT volume into a grid of visual tokens. Each textual finding initializes one query that reads every token through four dense differential cross-attention (DDCA) layers. A shared linear predictor scores the final finding token, and the attention weights that assembled it form the finding's 3D evidence map. We trained the main chest model, \modelname{}-HR, only on CT-RATE \cite{hamamci2026generalist} with its released reports and report-derived labels, without any disease-, box-, or voxel-level annotation (Methods, \hyperref[sec:m-datasets]{Datasets and independent cohort}). It reads each volume as a grid of 21,952 visual tokens, and all results below are from this model unless marked otherwise. We also trained the same architecture with the same recipe at the standard resolution, with one eighth as many tokens. This efficient variant, denoted \modelname{}, runs about 25 times faster. It appears below only where marked: in the resolution comparison, the design-choice ablations, and the token-deletion test.

\begin{figure}[!htbp]
    \centering
    \includegraphics[width=\textwidth,height=0.735\textheight,keepaspectratio]{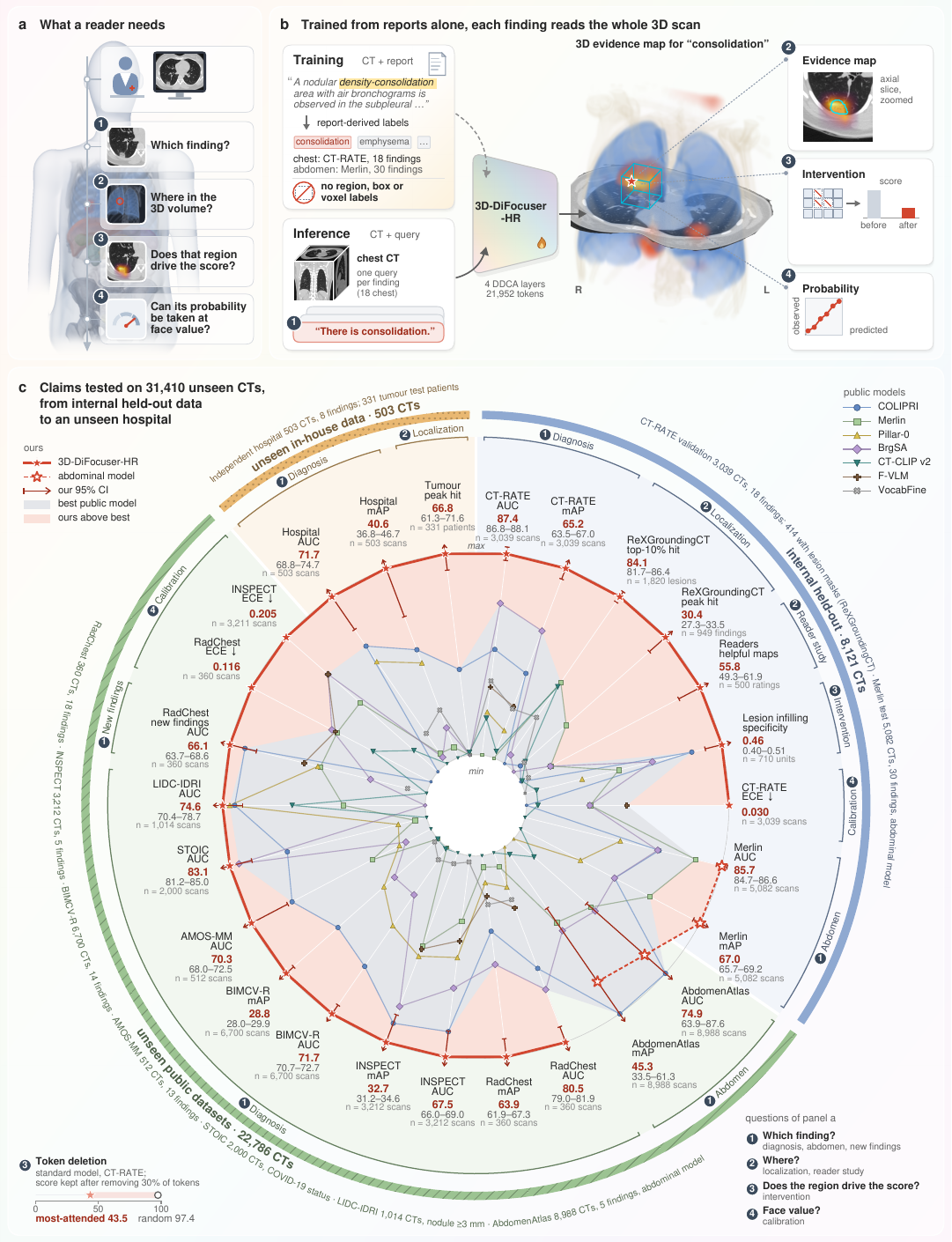}
    \caption{\textbf{Study overview and results.} \textbf{a} The four questions a reader asks of each finding that a 3D CT model reports. Background: illustrative body outline with renders of public CT-RATE and AbdomenAtlas CTs. \textbf{b} \modelname{}-HR is trained only from radiology reports and the labels derived from them. Each finding query reads all 21,952 image tokens (Fig.~\ref{fig:method}) and returns a 3D evidence map (2), whose evidence can be tested by intervention (3), together with a probability (4); the intervention and probability insets are schematic. Map: consolidation on a public CT-RATE validation scan (strongest 2\% of the volume in 3D, strongest 10\% of in-body cells on the slice; annotated lesion in cyan). \textbf{c} All benchmarks on one radar. Outer rings group the spokes by distance from the training data and list the cohorts with their numbers of CTs; numbered badges mark the question of panel a that each group tests. Each spoke is scaled on its own (weakest model inner, best outer; lower is outward for calibration error). \modelname{}-HR is shown in vermilion with 95\% CIs, the abdominal model (trained on Merlin) with hollow stars, and the public models as coloured lines, the best shaded grey. Tumour spoke: 331 in-house patients (VoxTell, trained with voxel masks, 79.46\%); new findings: five RadChest findings outside the training labels; lesion infilling: Fig.~\ref{fig:evidence}f; token-deletion inset: standard-resolution model. Grey text gives the number of evaluated units.}
    \label{fig:overview}
\end{figure}
Fig.~\ref{fig:overview}c places all benchmarks of this study side by side, grouped by what the model saw in training. Internal held-out data are the CT-RATE validation scans and the Merlin test split. Unseen public datasets were not used to train \modelname{}, even where the finding labels are shared, and unseen in-house data come from an independent hospital. Each spoke is normalized on its own, so the figure gives an overview rather than a comparison across benchmarks. The sections below report each task, beginning with the two tests closest to clinical use: clinical readers using the maps, and a hospital the model has never seen.

\input{main_result_tables}

\subsection{Readers find that the maps help locate findings}

\begin{figure}[!htbp]
    \centering
    \includegraphics[width=\textwidth]{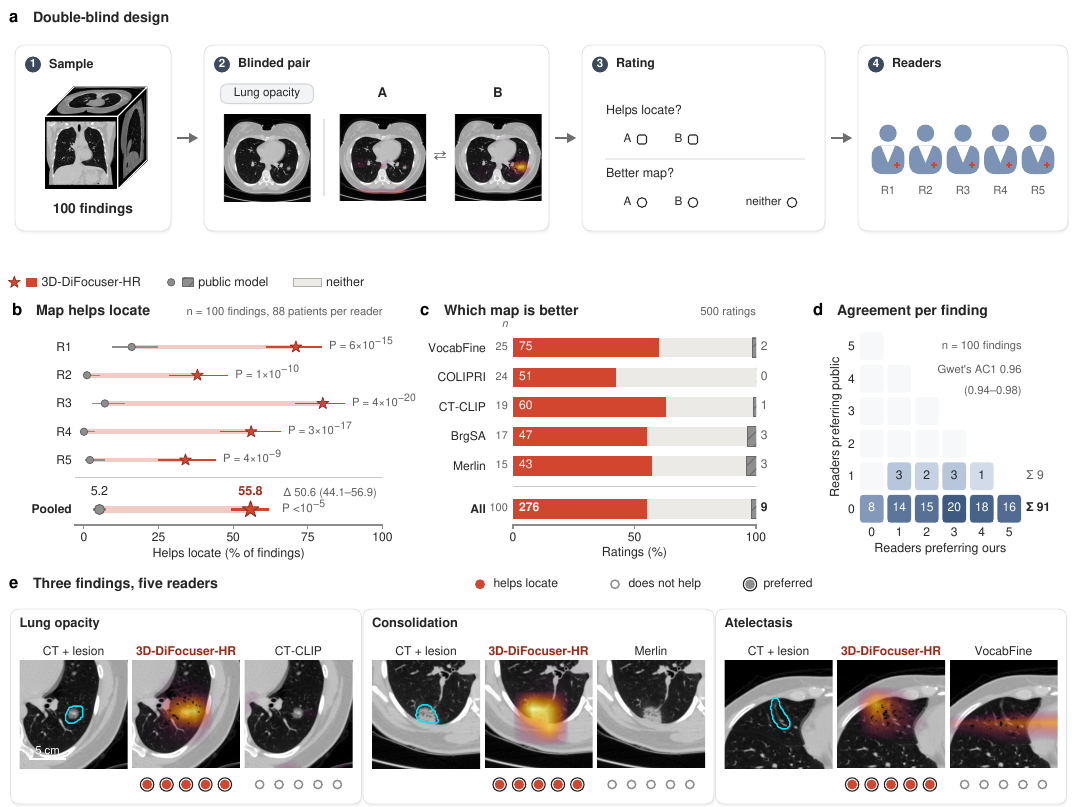}
    \caption{\textbf{Double-blind reader study.} \textbf{a} One hundred findings were sampled from the 414 ReXGroundingCT scans. For each, five readers saw the CT, the finding name, the report sentence and two unlabelled maps in random order: one from \modelname{}-HR and one from a randomly drawn public model. No lesion outline was shown. \textbf{b} Share of maps that helped each reader, and all readers together, locate the finding. \textbf{c} Which map the readers preferred, against each public model and overall. \textbf{d} For each finding, how many readers preferred each map. \textbf{e} Three findings with the lesion outlined in cyan, the two maps and each reader's answers. Error bars show exact 95\% confidence intervals for single readers and patient-cluster bootstrap intervals for the pooled estimate; $P$ values come from exact McNemar tests and a finding-level randomization test; Gwet's AC1 in d is given with its patient-cluster bootstrap interval. Scale bar, 5\,cm.}
    \label{fig:reader_study}
\end{figure}

Clinical readers found that the \modelname{}-HR map helped them locate the reported finding about ten times as often as a public model's map. In a double-blind study, five readers (four radiologists and one clinician trained in CT image reading) inspected 100 findings sampled at random from the held-out ReXGroundingCT scans (Methods, \hyperref[sec:m-reader]{Reader study}). Each finding was shown with its CT, finding name and report sentence, and with two evidence maps in randomized order and without lesion outlines: one from \modelname{}-HR and one from a randomly drawn public model (Fig.~\ref{fig:reader_study}a). Pooled over readers, 56\% of the \modelname{}-HR maps helped locate the finding, against 5\% of the public maps (difference 51 percentage points, 95\% CI 44--57; randomization test $P<10^{-5}$; Fig.~\ref{fig:reader_study}b). Each of the five readers rated the \modelname{}-HR map acceptable more often than the public map (McNemar $P<10^{-8}$ for each reader). In 276 of the 285 ratings that preferred one map, the readers chose the \modelname{}-HR map, and they did so against each of the five public models (Fig.~\ref{fig:reader_study}c).

Readers differed in how strict they were, but not in which map they preferred. Their acceptance rates for the \modelname{}-HR map ranged from 34\% to 80\%, so agreement on individual findings was fair (Fleiss' $\kappa$ 0.23). The direction of the difference, however, was the same for every reader, and agreement on it was high (Gwet's AC1 0.96). No finding was preferred for the public map by a majority of readers, and for 91 of the 100 findings no reader preferred it (Fig.~\ref{fig:reader_study}d). Fig.~\ref{fig:reader_study}e shows three findings with the answers of each reader.

\subsection{In an unseen hospital, the map finds the cancer and diagnosis transfers}

In a hospital the model had never seen, the \modelname{}-HR evidence map found the cancer in two of every three patients, more than twice as often as any report-supervised public model. We evaluated the 331 test patients whose tumour lies in a single lobe. Every model received the same query, which names the finding but not its location (Methods, \hyperref[sec:m-cohort]{Independent clinical cohort}). The peak of the \modelname{}-HR map fell in the annotated tumour box for 67\% of patients (95\% CI 61--72), against 28\% for the best public model, COLIPRI (Fig.~\ref{fig:overview}c). The other report-supervised models, Merlin, BrgSA, CT-CLIP v2, and VocabFine, almost never reached the tumour (at most 1\%). VoxTell, which is trained with voxel masks rather than reports and serves as a segmentation reference, reached 79\%.

Diagnosis also transferred to this hospital (Fig.~\ref{fig:diagnosis}a). Over eight report-derived findings in 503 pre-operative chest CTs, \modelname{}-HR reached a macro AUC of 71.7\%. This was 4.4 percentage points above the strongest public model, COLIPRI (paired 95\% CI of the difference 1.2--7.8).

\subsection{Evidence maps lead the reader to the lesion without region labels}

\begin{figure}[!htbp]
    \centering
    \includegraphics[width=\textwidth]{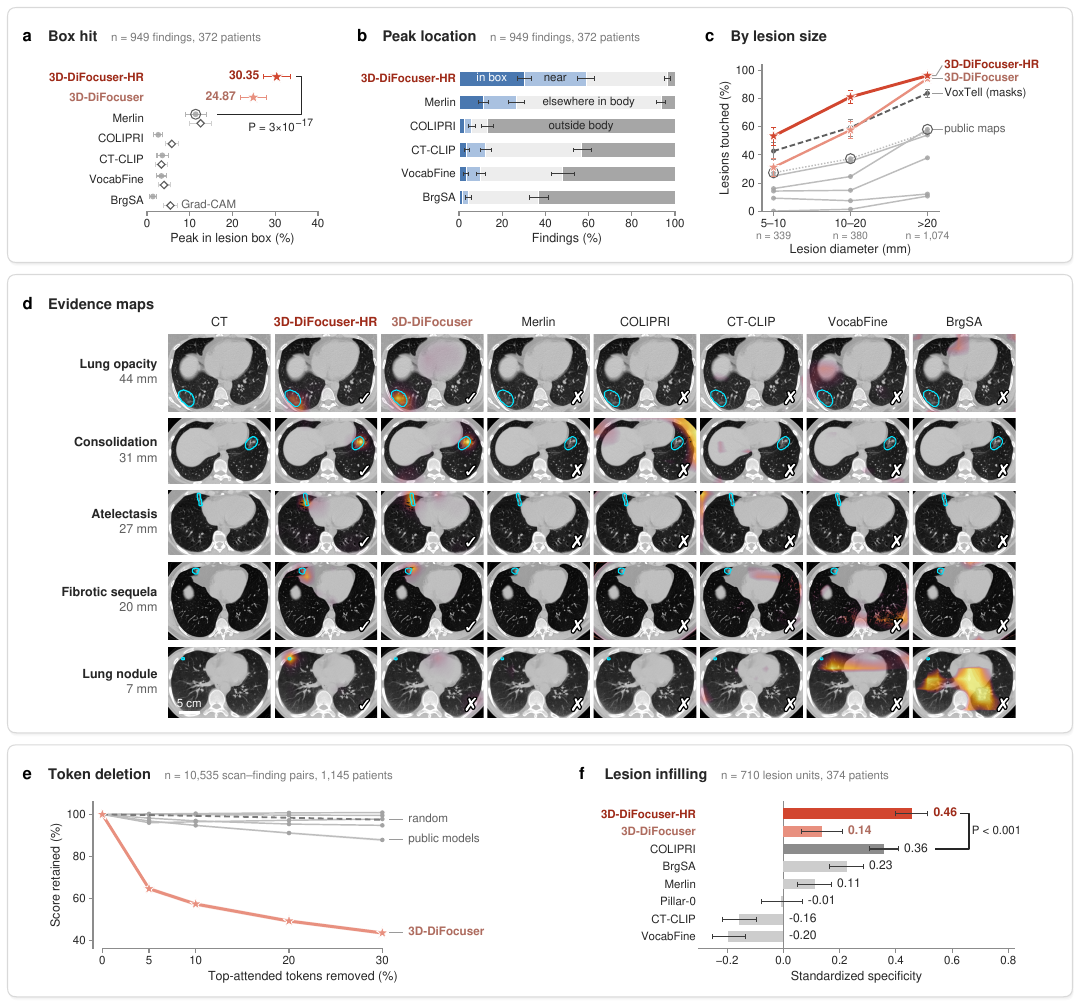}
    \caption{\textbf{Evidence maps lead the reader to the lesion, and the evidence drives the prediction.} \textbf{a}--\textbf{d} use class-name queries on the 414 ReXGroundingCT scans. \textbf{a} How often the hottest point of each map falls inside the lesion box, for native maps and Grad-CAM. \textbf{b} Where the hottest point falls when it misses. \textbf{c} How often the top 10\% of map cells touch the lesion, by lesion diameter; VoxTell is trained with voxel masks. \textbf{d} Five findings, each shown on the same axial slice for every model, with the top 10\% of body cells coloured and the lesion outlined in cyan. \textbf{e} The score of the standard-resolution model falls as its most-attended tokens are removed, but not when as many random tokens are removed. \textbf{f} Filling in the annotated lesions lowers the score of the queried finding more than that of the other findings, most for \modelname{}-HR (710 units from 374 patients). Error bars and bands show 95\% patient-cluster bootstrap intervals; the $P$ value in a is a patient-clustered McNemar test against Merlin (949 findings, 372 patients). Grey numbers give the sample size of each panel and, in c, the number of lesions in each size bin. Scale bar, 5\,cm.}
    \label{fig:evidence}
\end{figure}

Read by its hottest region, as a radiologist would read it, the evidence map lands on the reported lesion (Fig.~\ref{fig:evidence}a--d). Every map was scored by the same evaluator on the 414 ReXGroundingCT scans of the CT-RATE validation split, on which no compared model was trained (Methods, \hyperref[sec:m-grounding]{Grounding evaluation}). Queried by class name, the top 10\% of the \modelname{}-HR map touched 84\% of annotated lesions. This exceeded the mask-supervised VoxTell (70\%) and every public vision--language map, native or Grad-CAM (at most 46\%; Fig.~\ref{fig:evidence}c). Its single hottest cell, the strictest reading, fell inside the lesion box for 30\% of findings (Fig.~\ref{fig:evidence}a). This was 2.7 times (95\% CI 2.2--3.4) the rate of the strongest public model, Merlin. The margin over every baseline map was significant (paired bootstrap, $P<0.001$).

Fig.~\ref{fig:evidence}d shows the same comparison for five individual findings. For each class-name query, the \modelname{}-HR evidence map concentrates on the annotated lesion, whereas the public models spread their maps over the lungs, the mediastinum, or the body wall. The \modelname{}-HR map also reaches a nodule that the report measures at 4\,mm and that the standard map misses (Fig.~\ref{fig:evidence}d, bottom row).

A peak outside the box still leads the reader to the lesion (Fig.~\ref{fig:evidence}b). For 59\% of findings, the hottest cell of the \modelname{}-HR map lay in the lesion box, in the adjacent cell, or on another lesion annotated in the same scan, against at most 26\% for any public map. Its peak fell outside the body for 3\% of findings, so almost all of its misses stayed inside the body. Public maps other than Merlin, by contrast, placed their peak outside the body for 43\% to 87\% of findings.

The advantage was largest where lesions were smallest (Fig.~\ref{fig:evidence}c). For lesions of 5--10\,mm, the top 10\% of the \modelname{}-HR evidence map touched 53\% of lesions. This was about twice the rate of the best public map, native or Grad-CAM (27\%; difference 26 percentage points, 95\% CI 17--35). The mask-supervised VoxTell reached 43\%. A 5--10\,mm box fills only part of one map cell, so the adjacent cell already brings the reader to within about 2\,cm of the lesion. The hottest cell lay in the box or the adjacent cell for 23\% of these findings, against at most 12\% for public maps. At the standard resolution, the top 10\% of the map reached 31\% of 5--10\,mm lesions, against 53\% at high resolution, so resolution drives the small-lesion gain.

The map also indicates when it can be trusted. The more of its mass the map gathers in its top 1\% of cells, the more often its peak hits the box. The hit rate rose from 18\% in the least concentrated third of maps to 46\% in the most concentrated third (AUROC 0.67). No public map carried a usable signal of this kind. Concentration also flags diagnostic errors. On the CT-RATE validation scans, maps behind false-positive calls were less concentrated than maps behind true positives. A concentrated map can therefore be read directly, whereas a diffuse map marks a call that needs a closer look.

\subsection{The evidence drives the prediction}

Within \modelname{}, the tokens that the evidence map ranks highest carry the diagnostic score (Fig.~\ref{fig:evidence}e; this test used the standard-resolution model). Removing the 30\% most-attended tokens left 44\% of the score, whereas removing as many random tokens left 97\% of it. The map therefore ranks tokens by their influence on the score (Methods, \hyperref[sec:m-intervention]{Evidence-path intervention}).

Filling in the lesions annotated by radiologists lowered the score of the finding they belong to more than the scores of the other findings, also for 5--10\,mm lesions. This specificity was higher for \modelname{}-HR than for any public model (Fig.~\ref{fig:evidence}f). Deleting the lesions tests the evidence without using the map at all. Within \modelname{}-HR, on 699 scan--finding units from the 414 ReXGroundingCT scans, the queried finding lost more score than the other 17 findings for 69\% of units. The specificity held for lesions of 5--10\,mm, and findings whose evidence map places more mass on the lesion lost more of their score. We then let every model read the same perturbed volumes through its own preprocessing. The standardized specificity of \modelname{}-HR was 0.46, the highest of all models, against 0.36 for the next model, COLIPRI ($P<0.001$ for the difference). Pillar-0, CT-CLIP v2, and VocabFine had point estimates at or below zero. The standard-resolution model showed the same direction with a smaller standardized specificity, carried by lesions larger than 20\,mm, as expected from its coarser token grid.

\subsection{Diagnosis transfers to unseen datasets and is calibrated without refitting}

\begin{figure}[!htbp]
    \centering
    \includegraphics[width=\textwidth,height=0.76\textheight,keepaspectratio]{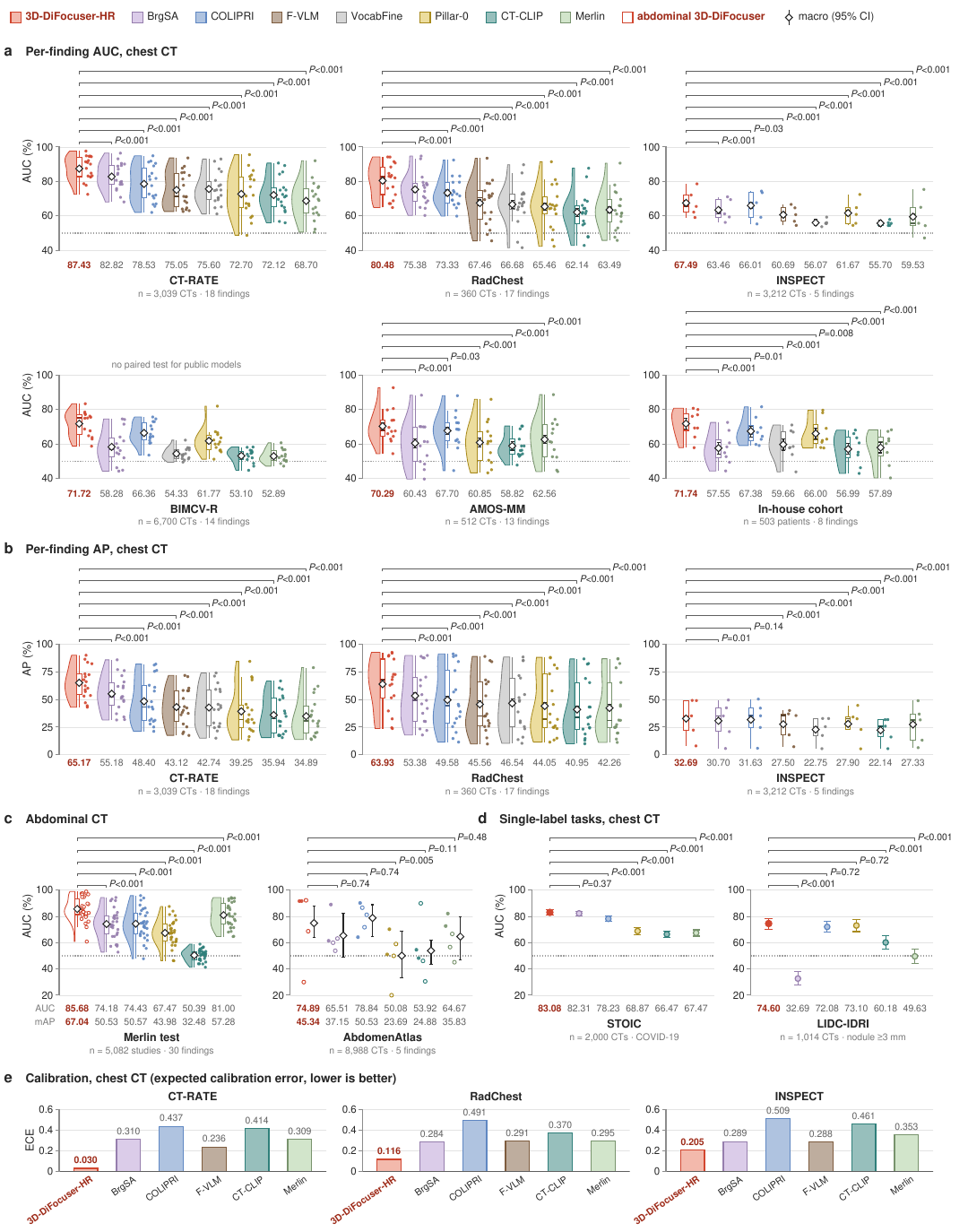}
    \caption{\textbf{Diagnosis, transfer, and calibration.} \textbf{a} Per-finding AUC of each model on the chest datasets, from internal held-out data (CT-RATE) to unseen public datasets and the unseen hospital. Each model is drawn as a half violin, a box with the median and interquartile range, and one point per finding; the diamond marks the macro AUC with its 95\% confidence interval, also printed below. \textbf{b} Per-finding average precision on the three chest benchmarks with report-derived labels. \textbf{c} The separate abdominal model, trained only on Merlin, on the Merlin test split and, without adaptation, on AbdomenAtlas, where open points mark findings with fewer than 100 positive volumes; macro mAP is printed below. \textbf{d} The two single-label tasks, STOIC (COVID-19) and LIDC-IDRI (lung nodules), with 95\% confidence intervals. \textbf{e} Expected calibration error of the probabilities as given, without fitting on the target data. Brackets give two-sided $P$ values of paired patient-cluster bootstrap tests of the macro difference between \modelname{}-HR (or the abdominal model) and each public model (10,000 replicates), Holm-corrected within each dataset and metric; BIMCV-R has no paired test because only per-finding results of its public models are available.}
    \label{fig:diagnosis}
\end{figure}

On the three chest benchmarks with report-derived labels, \modelname{}-HR had the highest macro AUC, mAP, and F1 of all compared models (Fig.~\ref{fig:diagnosis}a,b). CT-RATE tests the 18 report-derived labels the model was trained on. RadChest and INSPECT use the same label space on scans from other sites, so they test transfer across sites rather than across vocabularies. On CT-RATE, \modelname{}-HR reached a macro AUC of 87.4\%, against 82.8\% for the runner-up, BrgSA. In paired patient-cluster bootstrap tests, \modelname{}-HR exceeded every public model on CT-RATE and RadChest after Holm correction within each dataset (Fig.~\ref{fig:diagnosis}a,b). On INSPECT, its margin over the runner-up, COLIPRI, was significant when corrected within INSPECT ($P=0.03$) but not when the nine runner-up comparisons of the three benchmarks were corrected jointly ($P=0.10$). For the five RadChest findings outside the 18 training labels with at least 100 positive scans, the mean AUC was slightly higher than that of COLIPRI (66.1\% against 64.8\%; Fig.~\ref{fig:overview}c). The gain does not come from the labels alone, as the matched pooling control below shows.

Diagnosis also transferred to four unseen public chest CT datasets, including one from another country and reporting language (Fig.~\ref{fig:diagnosis}a,d). On BIMCV-R \cite{chen2024bimcvr}, a Spanish cohort, \modelname{}-HR reached a macro AUC of 71.7\% over 14 findings, against 66.4\% for the strongest public model, COLIPRI. On AMOS-MM \cite{amosmm2024,ji2022amos}, STOIC \cite{revel2021stoic} (COVID-19), and LIDC-IDRI \cite{armato2011lidc} (lung nodules), \modelname{}-HR again led every public model in AUC (Fig.~\ref{fig:diagnosis}a,d; Methods, \hyperref[sec:m-diagmetrics]{Diagnostic metrics}).

Used without fitting on the target set, the probabilities of \modelname{}-HR had the lowest Brier score and expected calibration error (ECE) of all models on CT-RATE, RadChest (18), and INSPECT. Relative to the strongest baseline in each dataset, ECE was 87\%, 59\%, and 29\% lower (Fig.~\ref{fig:diagnosis}e). The calibration comes from the finding-level predictor, which is trained to output probabilities; contrastive models output image--text similarities, which cannot be read as probabilities without fitting on target data.

Trained on abdominal reports, the same architecture also led abdominal diagnosis (Fig.~\ref{fig:diagnosis}c). A separate model, trained only on Merlin, reached a macro AUC of 85.7\% on the Merlin test split. This was 4.7 percentage points above the strongest baseline (95\% CI of the difference 3.6--5.7), with a larger margin in mAP. Transferred to the mapped AbdomenAtlas label space without target adaptation, it ranked second to COLIPRI. The difference of $-$4.0 AUC points (95\% CI $-$16.8 to 13.4) lay within the wide uncertainty of this transfer, so transfer across abdominal CT cohorts was competitive.

\subsection{Complete-grid reading and differential suppression each contribute}

\begin{figure}[!htbp]
    \centering
    \includegraphics[width=\textwidth]{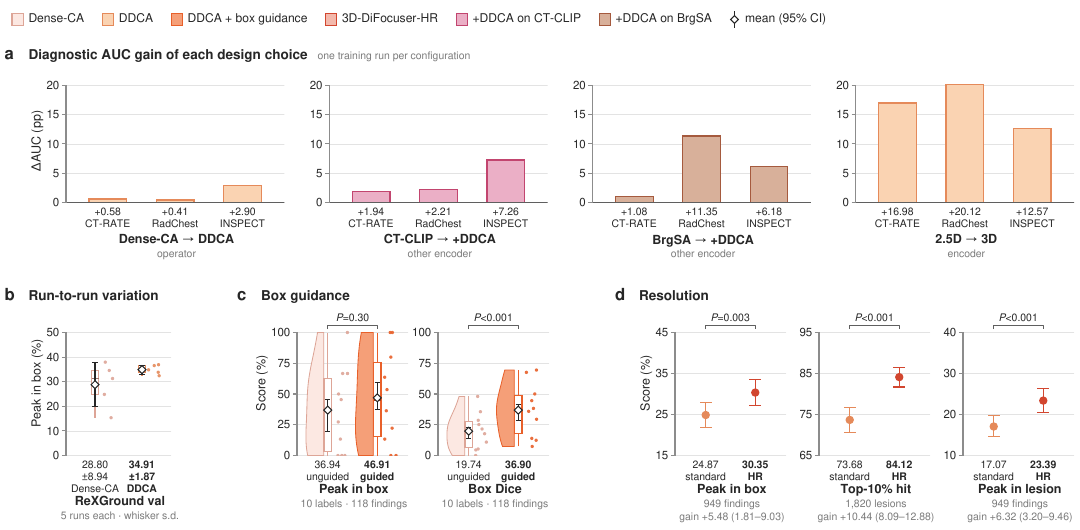}
    \caption{\textbf{What each design choice contributes.} All ablations use the standard-resolution model unless marked HR; each colour is one model version. \textbf{a} Change in diagnostic AUC on CT-RATE, RadChest and INSPECT when a single design choice is changed and everything else is kept: dense cross-attention replaced by DDCA, DDCA added to CT-CLIP and to a retrained BrgSA, and a slice-wise encoder replaced by the native 3D encoder; each bar is one training run. \textbf{b} Peak-in-box rate on the ReXGround validation set over five training runs of each attention operator (box, median and interquartile range; points, runs; diamond, mean; whisker, s.d.), showing that differential suppression also makes the map reproducible. \textbf{c} The same pathway with optional box guidance, before and after guidance, on the ReXGround validation set (10 labels, 118 findings from 48 patients); half violins, boxes and points show per-label values, and the diamond marks the label average with its patient-cluster bootstrap 95\% CI. \textbf{d} Grounding of the standard- and high-resolution models on the 414 CT-RATE validation scans, with patient-cluster bootstrap 95\% CIs (2,000 replicates); the gain of \modelname{}-HR and its 95\% CI are printed below. Brackets give two-sided $P$ values of paired patient-cluster bootstrap tests (10,000 replicates), one test per metric.}
    \label{fig:ablation_evidence_map}
\end{figure}

Each panel of Fig.~\ref{fig:ablation_evidence_map} changes one design choice and keeps everything else fixed; the ablations use the standard-resolution model, whose training cost allows repeated runs. Panel b repeats each operator five times; the other panels compare single training runs.

\textbf{Pooling the grid before the decoder lowers accuracy (matched control).} In the standard-resolution model, with the same encoder, labels, objectives, and schedule, mean-pooling the visual grid before a four-layer cross-attention decoder lowered CT-RATE validation AUC from 85.8\% to 84.3\% (mean over three seeds; Methods, \hyperref[sec:m-ablations]{Ablations}). Differential suppression added a further 0.6 points (Fig.~\ref{fig:ablation_evidence_map}a).

\textbf{Differential suppression improves both diagnosis and evidence (panels a, b).} Replacing dense cross-attention (Dense-CA in panel a) with DDCA raised AUC on every benchmark, most under external transfer (by 2.9 points on INSPECT). Its effect on the evidence map was larger still. On the ReXGroundingCT validation split, the label-averaged rate at which the map peak fell in the lesion box rose from 29\% to 35\% (mean of five runs). Its run-to-run standard deviation fell 4.8-fold. Suppressing responses shared by the paired maps thus makes the exposed evidence both more accurate and more reproducible.

\textbf{DDCA transfers to other encoders (panel a).} Attached to CT-CLIP or to a locally retrained BrgSA, DDCA raised AUC on every benchmark, by 1.1 to 11.4 points.

\textbf{Decoder depth and report-loss weight changed AUC little.} Decoder depth changed AUC by at most 0.7 points, and the report-loss weight changed CT-RATE validation AUC by at most 1.4 points (single runs).

\textbf{The same pathway absorbs box guidance (panel c).} On the same validation split, optional guidance from ReXGroundingCT boxes was added without a separate localization decoder. It raised the Dice overlap between the map and the lesion box by 17 percentage points (95\% CI 12--20). The label-averaged peak-in-box rate rose by 10 points, but its 95\% CI included zero.

\textbf{A native 3D encoder outperforms a slice-wise one (panel a).} With the token-grid interface, decoder, supervision, and evaluation held fixed, the native 3D encoder, which starts from masked-autoencoder pretraining, performs consistently better than a slice-wise encoder trained from scratch.

\textbf{Higher resolution sharpens the evidence (panel d).} Under class-name queries, higher resolution raised all three grounding scores by 5 to 10 percentage points: the peak-in-box rate, the top-10\% lesion hit rate, and the peak-in-lesion rate. All three 95\% CIs lay above zero.

\FloatBarrier

\section{Discussion}\label{sec:discussion}

In this study, we show that radiology reports alone can supervise a CT model whose findings are localizable, whose evidence can be tested, and whose probabilities can be read directly. Letting each finding read the complete 3D grid before pooling keeps small findings from being diluted, and differential suppression makes the resulting evidence map accurate and reproducible across runs. The localization advantage over public models was largest for small lesions, and the model transferred to abdominal CT, to an unseen hospital, and to four unseen public chest CT datasets, one from another country.

Because the evidence map is the attention of the decoder whose output is scored, it is part of the prediction rather than an explanation added after the fact, and it can be checked by intervention. On CT-RATE, removing its highest-ranked tokens removed most of the prediction of the standard-resolution model, whereas removing as many random tokens barely changed it. The map is nonetheless a summary---its positive part, averaged over layers and heads---rather than the full signed computation. Deleting the lesions annotated by radiologists, a test that does not use the map, showed that the score of a finding depends on its own lesion and not on the lesions of other findings.

These results extend earlier volumetric vision--language models. CT-CLIP, BrgSA, Merlin, COLIPRI, and Pillar-0 learn from paired scans and reports but match language to a pooled volume representation \cite{hamamci2026generalist,lai2025brgsa,blankemeier2026merlin,wald2026colipri,agrawal2025pillar0}; in our evaluation, their maps, read natively or by Grad-CAM, rarely placed their peak in the lesion box. Models that localize findings in 3D, such as CT-GLIP, RadFinder, and VoxTell, learn from grounded image--text pairs, mined snippet--slice correspondences, or segmentation masks \cite{lin2024ctglip,ging2026radfinder,rokuss2025voxtell}. \modelname{} uses none of these, yet its map reached more annotated lesions, including 5--10\,mm lesions, than the mask-supervised VoxTell; VoxTell remained ahead in localizing the in-house tumours. Differential attention was introduced to suppress shared context in self-attention and in global vision--language encoders \cite{ye2025differential,hammoud2025diffclip}; applied here to finding-conditioned cross-attention over a volume, its largest effect was on the accuracy and run-to-run reproducibility of the evidence map.

For clinical use, the evidence has to be usable by a reader on data the model has never seen. Readers judged that the map helped them locate the finding about ten times as often as a public model's map, and in an unseen hospital the map peak fell in the tumour box for two of three patients. The concentration of a map also indicated when its peak could be trusted, so a diffuse map can flag a call for closer review. Because the probabilities were the best calibrated without recalibration, they can be read at face value.

This study has limitations. Diagnosis on CT-RATE is in-distribution for a model trained on its report-derived labels, so transfer, matched controls, and grounding carry the comparison with zero-shot models, and baseline probabilities were compared as released. The evidence map directs the reader to a region of about 2\,cm rather than outlining the lesion, and the higher resolution that sharpens it costs about 25 times the computation of the standard-resolution model. The independent clinical cohort comes from a single hospital and a surgical population, and per-finding operating points remain to be set before clinical use. The blinded reader study covered five readers (four radiologists and one trained clinician) and 100 findings; a larger reader study and prospective multi-centre validation will show whether the maps shorten the search for a reported finding in practice.

In conclusion, supervision from radiology reports alone yields a 3D CT model whose findings come with an evidence map that can be tested by intervention and with probabilities that can be read directly, and clinical readers found its maps useful on data the model had never seen.

\section{Methods}\label{sec:methods}

\subsection{Datasets and independent cohort}\label{sec:m-datasets}

We pretrain the main chest model only on CT-RATE \cite{hamamci2026generalist}, using its released reports and report-derived labels without additional disease-, box-, or voxel-level annotation. The 18 labels are not annotated per scan: CT-RATE assigns them to every report with a RadBERT text classifier fine-tuned on a manually labelled subset of reports \cite{hamamci2026generalist}, so the labels follow one fixed definition and granularity across the whole dataset. We follow the CT-RATE split of CT-CLIP \cite{hamamci2026generalist}: the model is trained on the official training split and evaluated on the official validation split (3,039 volumes from 1,304 patients), with no patient in common. Target-label-free transfer is evaluated on RAD-ChestCT (RadChest) \cite{draelos2020radchestct} and INSPECT \cite{huang2023inspect}, whose scans play no part in training or selection. Grounding uses ReXGroundingCT (ReXGround) \cite{baharoon2025rexgroundingct}, whose annotated scans are drawn from both CT-RATE partitions. The main grounding results (Fig.~\ref{fig:evidence}a--d, Supplementary Figs.~4 and 5, and Fig.~\ref{fig:ablation_evidence_map}d) use the 414 annotated scans that come from the CT-RATE validation split: no compared model was trained on them, and their region masks were never used. The operator and box-guidance ablations (Fig.~\ref{fig:ablation_evidence_map}b,c) use the ReXGround validation split, whose 49 annotated volumes belong to the CT-RATE training partition: their images and report-derived labels were seen during training, though their masks were not, except by the box-guided variant, which is trained on ReXGround training boxes. These panels therefore compare operators under identical exposure rather than measuring localization on unseen scans. RadChest uses an 18-label mapping; INSPECT uses five mapped findings for target-label-free evaluation and four for frozen probing. BIMCV-R \cite{chen2024bimcvr} provides a public cohort from another country, the Valencian region of Spain (6,700 chest CTs whose machine-translated reports provide the CT-RATE findings; 14 findings with at least 30 positive scans). Three further public chest CT datasets, none used in training, test transfer: AMOS-MM \cite{amosmm2024,ji2022amos} (512 scans with a chest report; 13 findings), STOIC \cite{revel2021stoic} (2,000 CTs; COVID-19 RT-PCR status, read with the lung-opacity query, as CT-RATE has no pneumonia finding), and LIDC-IDRI \cite{armato2011lidc} (1,014 CTs; nodule of at least 3\,mm). Separately, we train a 30-label abdominal model only on Merlin \cite{blankemeier2026merlin} and evaluate it unchanged on Merlin and AbdomenAtlas \cite{li2024abdomenatlas}. An independent clinical cohort of 503 pre-operative chest CTs, one per patient and from a hospital outside all training data, tests the chest model without adaptation on the eight CT-RATE findings with at least 20 positive scans, read from its radiology reports (Independent clinical cohort below).

Supplementary Table~12 separates the supervision each dataset releases from its use in this work. The default model introduces no new disease-, box-, or voxel-level manual annotations: diagnosis follows released report-derived labels, and ReXGround region annotations are reserved for evaluation unless an experiment is explicitly identified as optional spatial guidance.

\phantomsection\label{sec:m-cohort}\textit{Independent clinical cohort.} The cohort comprises 503 pre-operative chest CTs, one scan per patient, from a hospital outside all training data. The scans were acquired as thin-section chest CT ($512\times512$ matrix, in-plane pixel spacing about 0.65--0.72\,mm, slice thickness 0.6--1.0\,mm for most scans) and are preprocessed exactly as the CT-RATE volumes. Reports were written in Chinese. Each report was first anonymized, removing all sensitive information (patient names, identifiers, and dates); the anonymized text was then processed by a large language model called through its API from a local script (DeepSeek, deepseek-chat, temperature 0), which translated it into English and assigned the CT-RATE findings; for every finding it assigned, it had to return a verbatim quote of the supporting report sentence, and each quote was checked automatically for presence in the report and for negation. Two deterministic rules then applied: medical material requires an explicit device or material word, and lymphadenopathy requires a node described as enlarged or measuring at least 1.0\,cm. Eight findings have at least 20 positive scans: arterial wall calcification (77), coronary artery wall calcification (51), lymphadenopathy (68), emphysema (56), lung opacity (314), pulmonary fibrotic sequela (276), pleural effusion (20), and bronchiectasis (21). The extracted labels were verified by manual review of a random sample of 100 reports, which agreed with 96.6\% of the 800 label decisions. For tumour localization, each scan has an annotated tumour mask; patients were split once at random into 100 development and 403 test patients, and the 419 patients whose tumour lies in a single lobe (88 development, 331 test) are scored. Every model reads the same location-free query through the shared evaluator and its own preprocessing. \modelname{} expresses a query through its CT-RATE classes (lung nodule, lung opacity, consolidation); the class was chosen on the development patients, and every model is reported with the same query on the test patients, with 2,000 patient bootstrap replicates.

\textit{Ethics.} The retrospective use of the independent clinical cohort was approved by the institutional ethics committee (approval number KY2026782). All scans and reports were de-identified before analysis; reports were anonymized, removing all sensitive information, before any text was processed through the language-model API. All public datasets were used under their respective data-use agreements.

\subsection{Model}\label{sec:m-model}

Given a volume $X$ and a finding set $\mathcal{C}=\{c_1,\ldots,c_M\}$, the image encoder produces tokens $Z\in\mathbb{R}^{N\times d}$, and the text module initializes an evidence token $\mathrm{Det}_{0,c}$ for each finding $c$. A stack of $L$ cross-attention layers repeatedly retrieves evidence from $Z$ and updates $\mathrm{Det}_{l-1,c}$ into $\mathrm{Det}_{l,c}$, where $l\in\{1,\ldots,L\}$. A shared predictor scores the final token $\mathrm{Det}_{L,c}$, so the decoder needs no label-specific output heads.

\begin{figure}[!htbp]
    \centering
    \includegraphics[width=\textwidth]{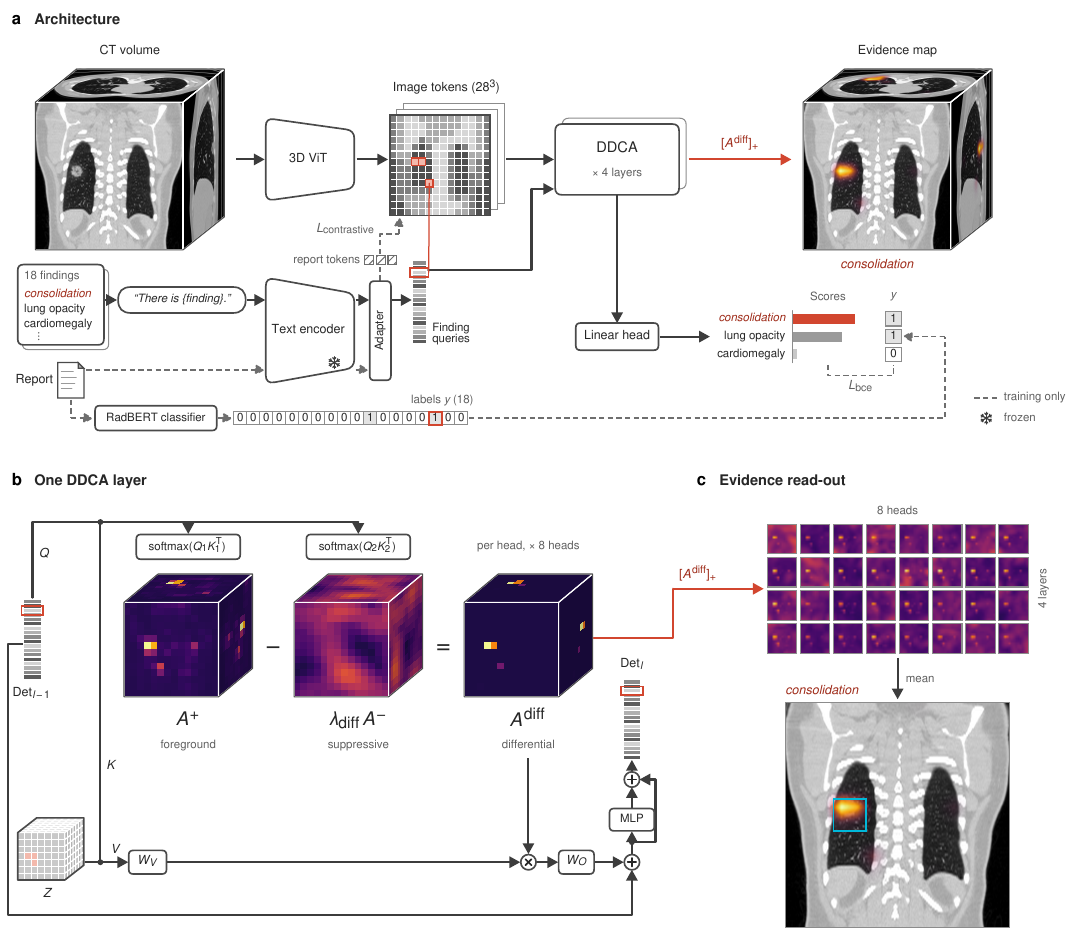}
    \caption{\textbf{Architecture of 3D-DiFocuser.} \textbf{a} A 3D vision transformer turns the CT into a $28^3$ grid of image tokens. On the text side, each of the 18 CT-RATE findings is written as the prompt ``There is \{finding\}.'' and encoded by a frozen text encoder and a trained adapter into a finding query. The report itself serves two purposes during training: a RadBERT classifier extracts its finding labels, which supervise the scores of a shared linear head, and its tokens are aligned with the image tokens by a contrastive loss. Four DDCA layers let each query read the whole token grid. \textbf{b} Within one DDCA layer, two attention maps are computed for each query, and the suppressive map $A^{-}$ is subtracted from the foreground map $A^{+}$ before the values are weighted. \textbf{c} Averaging the positive part of $A^{\mathrm{diff}}$ over all layers and heads gives the 3D evidence map, shown here for consolidation on a public CT-RATE validation scan as the strongest 2\% of the volume, with the annotated lesion box outlined in cyan. Map tiles and bars are illustrative.}
    \label{fig:method}
\end{figure}

\textit{3D CT encoder and tokenization.} We initialize a 3D ViT from a CT masked-autoencoder checkpoint \cite{chen2022multi}. Anisotropic $16\times16\times8$ patches divide the $224\times224\times112$ input into a $14\times14\times14$ grid of $N=2744$ visual tokens. Retaining all tokens allows each finding query to aggregate evidence across the encoded volume rather than from a pooled representation.

\phantomsection\label{sec:m-hr}\textit{Higher-resolution variant.} \modelname{}-HR uses the same architecture, encoder initialization, objectives, and optimizer settings as the standard model. Volumes are resampled to $0.75\times0.75\times1.5$ mm, fitted to $512\times512\times256$ voxels, and cropped to $448\times448\times224$, which covers the same physical field of view as the standard $224\times224\times112$ crop at $1.5\times1.5\times3.0$ mm. The same $16\times16\times8$ patches then give a $28\times28\times28$ grid of 21,952 visual tokens, eight times as many as the standard model. Both variants have the same 236.0M parameters. With cached text queries at batch size 1 on one H100 NVL, the standard model processes 30.1 volumes/s against 1.18 for \modelname{}-HR (797 against 21,909 GFLOPs per scan), about 25 times faster.

\textit{Image preprocessing.} Each NIfTI volume is canonicalized to LPS and resampled in physical space to $1.5\times1.5\times3.0$ mm before cropping. Intensities are clipped to $[-1000,1000]$ HU and mapped to $[-1,1]$. Non-3D volumes and files with invalid geometry are skipped and recorded rather than assigned a guessed orientation. The SimpleITK array is fitted in $Z\times Y\times X$ order to $128\times256\times256$, transposed to the model's $H\times W\times D$ convention, and cropped to $224\times224\times112$. Abdominal experiments retain the same orientation, intensity, and tensor-order contract.

\textit{Text queries.} We encode each disease prompt $t_c$ with frozen Med-KEBERT~\cite{zhang2023knowledge} and adapt it through a lightweight residual MLP, $\mathrm{Det}_{0,c}=g_{\phi}(f_{\text{text}}(t_c))$. Cached queries share one BCE-trained scalar predictor. The frozen prompt path ends in a fixed, randomly initialised linear projection of the Med-KEBERT sentence embedding (BrgSA's \texttt{BertEncoderWithProj}); its seed (2305214037) and weights are saved with the query files, so that new prompts can be encoded in the trained query space.

Disease names are encoded once by the frozen clinical text encoder and cached; evaluation uses the cached queries of the trained findings. Present/absent targets use $1/0$, while missing or uncertain entries are masked out of BCE. After invalid volumes are skipped, labels are realigned by volume identifier.

\textit{Dense differential cross-attention.} At layer $l\in\{1,\ldots,L\}$, each finding token reads every visual token through a foreground branch, while a paired suppressive branch removes responses shared by both maps. Let $\mathrm{Det}_{l-1}\in\mathbb{R}^{M\times d}$ collect the $M$ finding tokens, $Z\in\mathbb{R}^{N\times d}$ the visual grid, and $j\in\{1,\ldots,H\}$ index heads. The branches use separate query/key projections and a shared value stream:
\begin{equation}
    Q_{r}^{l,j}=\operatorname{LN}(\mathrm{Det}_{l-1})W_{Q_r}^{l,j},\quad
    K_{r}^{l,j}=\operatorname{LN}(Z)W_{K_r}^{l,j},\quad r\in\{1,2\},\quad
    V^{l,j}=\operatorname{LN}(Z)W_{V}^{l,j}.
\end{equation}
The two normalized attention distributions correspond directly to the foreground and background maps in Fig.~\ref{fig:method}:
\begin{equation}
    A^{+,l,j}=\operatorname{softmax}\!\left(
    \frac{Q_{1}^{l,j}(K_{1}^{l,j})^\top}{\sqrt{d_{\mathrm{head}}}}\right),\qquad
    A^{-,l,j}=\operatorname{softmax}\!\left(
    \frac{Q_{2}^{l,j}(K_{2}^{l,j})^\top}{\sqrt{d_{\mathrm{head}}}}\right).
\end{equation}
Their signed difference and shared-value output are
\begin{equation}
    A^{\mathrm{diff},l,j}=A^{+,l,j}-\lambda_{\mathrm{diff}}^{l,j}A^{-,l,j},\qquad
    \lambda_{\mathrm{diff}}^{l,j}=\sigma(\alpha^{l,j}),\qquad
    \widehat O^{l,j}=A^{\mathrm{diff},l,j}V^{l,j}.
\end{equation}
We concatenate and project the head outputs, $O^l=\operatorname{Concat}_{j}(\widehat O^{l,j})W_O^l$. The signed operator $A^{\mathrm{diff},l,j}$ need not sum to one; $\lambda_{\mathrm{diff}}^{l,j}\in(0,1)$ bounds subtraction while permitting near-complete cancellation. Residual updates give $\widetilde{\mathrm{Det}}_l=\mathrm{Det}_{l-1}+O^l$ and $\mathrm{Det}_l=\widetilde{\mathrm{Det}}_l+\operatorname{MLP}^{l}(\operatorname{LN}(\widetilde{\mathrm{Det}}_l))$. For grounding, each head yields
\begin{equation}
    G_{m,n}^{l,j}=\frac{[A_{m,n}^{\mathrm{diff},l,j}]_+}
    {\sum_{n'=1}^{N}[A_{m,n'}^{\mathrm{diff},l,j}]_+ + \epsilon},
\end{equation}
where $m$ and $n$ index queries and visual tokens. The final non-negative evidence map is $G_{m,n}=(LH)^{-1}\sum_{l,j}G_{m,n}^{l,j}$.

\textit{Inference and grounding.} At inference, a label prompt initializes $\mathrm{Det}_{0,c}$ and the shared predictor scores $\mathrm{Det}_{L,c}$. Localization needs no separate decoder: $G_c$ is reshaped to the $14\times14\times14$ grid ($28\times28\times28$ for the higher-resolution variant) and trilinearly upsampled. ReXGround masks undergo the same orientation, resampling, crop, and padding transforms as the image using nearest-neighbor interpolation; boxes are derived afterward.

\subsection{Training objective}\label{sec:m-objective}

\textit{Finding-conditioned diagnostic supervision.} For volume $i$ and finding $c$, the shared linear predictor converts the final evidence token $\mathrm{Det}_{L,i,c}$ into one scalar diagnosis logit, $s_{i,c}=w^\top\mathrm{Det}_{L,i,c}+b$. We optimize these logits over observed case--finding labels using masked BCE:
\begin{equation}
    \mathcal{L}_{\mathrm{bce}} =
    \frac{1}{|\Omega|}\sum_{(i,c)\in\Omega}
    \operatorname{BCEWithLogits}(s_{i,c}, y_{i,c}),
\end{equation}
where $\Omega$ contains observed pairs from CT-RATE's released report-derived labels, requiring no new manual annotation; unavailable entries are excluded, not treated as negatives.

\textit{Report-grounded global alignment.} Finding-level supervision decomposes each scan into a set of diagnostic targets but does not preserve the complete scan-level context expressed in its radiology report. We therefore complement the diagnostic objective with pairwise sigmoid alignment between scans and reports following SigLIP \cite{zhai2023siglip}, in which each scan--report score averages, in both directions, the best cosine similarity of each image token to the report's word tokens and of each word token to the image tokens. This objective regularizes the visual encoder with report-level context; it adds no parameters to the finding-conditioned prediction pathway, but it does update the text adapter, which the report tokens and the finding queries share. Unless stated otherwise, the CT-RATE model reported in the main comparison combines these two supervision granularities as $\mathcal{L}=\mathcal{L}_{\mathrm{bce}}+\lambda_{\mathrm{report}}\mathcal{L}_{\mathrm{contrastive}}$ (Fig.~\ref{fig:method}). The clinical text encoder remains frozen; the image encoder, adapter, DDCA layers, and shared linear predictor are optimized jointly.

\subsection{Evaluation protocols and diagnostic metrics}\label{sec:m-evalprot}

Evaluation proceeds from source-domain diagnosis to target-label-free transfer, supervised frozen probing (standard-resolution model; Supplementary Note~4), and spatial evidence inspection. Checkpoints and prompt mappings are fixed before target evaluation; only frozen probing fits a lightweight head with target supervision. Each system retains its released input contract: ours uses LPS orientation, $0.75\times0.75\times1.5$ mm spacing for \modelname{}-HR ($1.5\times1.5\times3.0$ mm for the standard-resolution model), fixed HU clipping, and the training crop, while baselines use their model-specific preprocessing. Baseline entries in Supplementary Table~7 are computed from per-scan predictions of the released checkpoints, which the paired patient-cluster bootstrap requires. The supervised probes use fixed query-conditioned features and one lightweight predictor per label; INSPECT has no target training split in this protocol, so its predictors transfer from the CT-RATE training labels. The abdominal system is trained only on Merlin and selected by Merlin validation AUC, and the same query bank and weights are used for both abdominal test sets.

\phantomsection\label{sec:m-diagmetrics}\textit{Diagnostic metrics.} We report macro AUC, mAP, and macro F1 for diagnosis and transfer; AUC and mAP are the primary threshold-free metrics. For every dataset subset, the macro metrics exclude labels whose known targets contain only one class. Let $\mathcal{L}_2$ be the remaining two-class labels. For label $\ell$, the reported class-frequency-weighted binary F1 is
\begin{equation}
\mathrm{F1}_{\ell}=\frac{n_{\ell,+}F1_{\ell,+}+n_{\ell,-}F1_{\ell,-}}{n_{\ell,+}+n_{\ell,-}},\qquad
\mathrm{F1}=\frac{1}{|\mathcal{L}_2|}\sum_{\ell\in\mathcal{L}_2}\mathrm{F1}_{\ell},
\end{equation}
a macro average across labels after each label's positive- and negative-class F1 values are weighted by their class frequencies, not a global micro F1. For locally evaluated probability scores, per-class thresholds follow the BrgSA evaluation protocol \cite{lai2025brgsa}: we scan $\operatorname{linspace}(0,1,100)$, select the threshold closest to the ideal ROC point, break ties toward the higher threshold, and apply the strict rule $s>t$. Every baseline value in this article is computed by us from the per-scan outputs of the released checkpoints through the same evaluators; none is copied from the original publications, apart from the pretraining data sizes and parameter counts in Supplementary Table~1. The AbdomenAtlas mapping contains ten labels, of which only five have both positive and negative known targets; every AbdomenAtlas metric averages these five labels.

Full estimates with 95\% confidence intervals are given in Supplementary Table~15.

\subsection{Grounding evaluation}\label{sec:m-grounding}

Each ReXGroundingCT finding sentence is assigned to at most one of the 18 CT-RATE labels by ordered regular-expression rules fixed before any model was run (Supplementary Table~6); unmapped findings are excluded for every model, so all models are queried by the same class names. For class-name grounding we report Box hit (the map peak lies in the bounding box of the finding), Union (the map peak lies in a grid cell covered by the union of the finding's lesion masks), and Top-10\% evidence (the top 10\% of grid cells within the body touch the lesion), with patient-cluster bootstrap intervals; Box hit and Union are averaged over findings, Top-10\% over lesion instances. Top-10\% is a lenient criterion and is reported together with its exact random rate. The ablations report BBox Pointing (the label-averaged peak-in-box rate in Results), the same peak-in-box criterion averaged first within each of the ten mapped labels and then across labels, so that the ten labels contribute equally despite their unequal frequencies; its values are therefore not comparable with the finding-averaged Box hit. Oracle-size BBox Dice (the Dice overlap with the lesion box in Results) ranks voxels and sets $k$ to the ground-truth box voxel count for each instance, a threshold-independent measure of spatial overlap. Every model's map is mapped back to the original CT through that model's own preprocessing and resampled onto one shared grid of about 24\,mm cells, on which the same evaluator scores all maps, including those of \modelname{}-HR. For \modelname{}, each head's signed attention difference is first rectified and normalized over visual tokens; the resulting non-negative maps are then averaged across heads and decoder layers. This map summarizes, but does not reproduce, the computation: the predictor scores a token built from the signed differences at every layer. CT-CLIP uses cosine similarity between each visual token and the positive prompt, BrgSA uses normalized local-token--positive-text similarity, and COLIPRI uses positive-prompt patch--text similarity; Pillar-0, which is used in the evidence-path intervention, is ranked by input-gradient saliency, the absolute gradient-times-input magnitude of the positive-minus-negative prompt logit averaged over input channels. For the five public report-supervised models, Grad-CAM of the global score is evaluated as a post-hoc alternative. VoxTell is prompted with the same class names, and TotalSegmentator, which is query-agnostic, contributes its lung-nodule mask for every finding; both are trained with voxel masks and serve as references rather than competitors.

\textit{Peak location and map concentration.} A peak outside the box of its finding is assigned, in this order, to a grid cell adjacent to the box (one cell in any direction), to a cell covered by another annotated finding of the same scan, or to the tissue of its cell; a cell counts as outside the body when fewer than half of its voxels belong to the largest connected component above $-900$\,HU. Concentration is the share of a map's mass within the body that falls in its top 1\% of cells. Its AUROC for a box hit and all intervals in Supplementary Table~10 come from 2,000 scan-level bootstrap replicates. For diagnosis, each finding's threshold gives 90\% sensitivity on the CT-RATE validation split, and concentration is computed on the native token map of \modelname{}-HR within the body.

Full grounding and concentration estimates with 95\% confidence intervals are given in Supplementary Table~16.

\subsection{Reader study}\label{sec:m-reader}

One hundred findings were sampled at random from the class-name grounding runs of \modelname{}-HR on the 414 ReXGroundingCT scans of the CT-RATE validation split, and each was paired with the map of one public model drawn at random (VocabFine 25, COLIPRI 24, CT-CLIP v2 19, BrgSA 17, Merlin 15 findings). Both maps were those scored by the shared evaluator, upsampled and scaled as in Fig.~\ref{fig:evidence}d. Five readers took part: two senior radiologists (more than 10 years of experience), two junior radiologists (fewer than 10 years), and one clinician trained in CT image reading. In a web viewer with adjustable window, readers saw the CT, the finding name and its report sentence, and the two maps labelled A and B; which model was A was randomized per reader and finding and stored only on the server. No lesion outline was shown. The guideline defined a map as acceptable when, in the reader's judgement, it drew attention to the reported finding, without requiring the finding to be its brightest spot or the map to outline the lesion, and as not acceptable when it did not help to find the finding. For each finding, readers rated each map as acceptable or not and chose the better map, or neither when both were unacceptable. Acceptability was compared within reader by exact McNemar tests. Inter-reader agreement on the same 100 findings was summarized by Fleiss' $\kappa$ over the five readers, pairwise Cohen's $\kappa$, and raw agreement. Agreement on the direction of the comparison (public map preferred or not) was summarized by raw pairwise agreement and Gwet's AC1 \cite{gwet2008computing}, because with 98\% of ratings in one category $\kappa$ is not informative. Reader-pooled shares are given with 95\% CIs from 2,000 bootstrap replicates that resample patients (88 patients) with all their findings; the pooled difference between the two maps is tested by a finding-level sign-flip randomization test with 100,000 flips, valid because the A/B position of the two maps was randomized, and reported as a bound because no flip reached the observed difference.

Per-reader and pooled estimates with 95\% confidence intervals are given in Supplementary Table~17.

\subsection{Evidence-path intervention}\label{sec:m-intervention}

We intervene on the latest visual-token representation that remains on each model's native scoring path. \modelname{} ranks tokens by cross-attention; dual encoders without query-conditioned attention use positive-prompt token--text cosine similarity. For positive CT-RATE case--label pairs (10,535 pairs from 1,145 patients), the top 5\%, 10\%, 20\%, and 30\% ranked tokens are replaced by the within-volume mean token, scores are normalized by the clean prediction, and five equal-size random removals provide the reference. BrgSA recomputes its final-block CLS and dictionary score after deleting penultimate tokens. Because intervention depths and scoring paths differ, each curve checks one model and the curves do not rank the models.

Expert-lesion deletion does not use the evidence map. On the 414 ReXGround scans of the CT-RATE validation split, each unit is one scan and one mapped CT-RATE label, and its mask is the union of the annotated lesions of every finding mapped to that label, transformed into the model's input space with the same preprocessing as the image and dilated by two voxels. The masked voxels are replaced by mask-excluded Gaussian infill (normalized convolution of the image with the mask zeroed, $\sigma=3$ voxels, doubled until every masked voxel has support, at most 48), so no lesion voxel contributes to its own fill, and the whole volume is re-encoded. The outcome is the specificity of the score drop: the drop of the queried finding's logit minus the mean drop of the other 17 findings' logits under the same deletion, so that a change of the image affecting all findings alike cancels. Confidence intervals come from 2,000 patient-cluster bootstrap replicates; inference is in fp32. For the comparison across models, the same lesions are filled in once on the original CT (dilation 3\,mm, $\sigma=4.5$\,mm), every model reads the perturbed volume through its own released preprocessing and scores the 11 ReXGround class names, and the specificity is standardized by its standard deviation over units because the score scales of the models differ. The two protocols therefore differ in unit set and contrast: the within-model analysis fills lesions in the model's own input grid and keeps the 699 of 712 units (372 patients) whose lesions survive the crop and admit size-matched random controls, contrasting against the other 17 CT-RATE findings; the cross-model analysis keeps the 710 units (374 patients) scored by every model and contrasts against the other ten ReXGround class names.

Full intervention estimates with 95\% confidence intervals are given in Supplementary Table~18.

The set of baselines differs between analyses because not every public model exposes the output an analysis needs: per-token maps for grounding, image features for frozen probing, and comparable scores for calibration. Calibration uses the probabilities as given, without fitting on the target set: the sigmoid output of \modelname{}, and for each public model the softmax over a paired positive and negative prompt per finding, since a single-prompt similarity is not a probability; ECE is the mean over findings of the ten-bin expected calibration error.

\subsection{Ablations}\label{sec:m-ablations}

The development sweeps vary the report-grounded alignment weight over $\{0,0.03,0.1,0.3,1.0\}$ and decoder depth over $\{2,4,8\}$ (Supplementary Fig.~2). Transfer benchmarks do not participate in checkpoint or hyperparameter selection.

Full ablation estimates are given in Supplementary Table~19.

\emph{Slice-wise encoder control.} Only the native 3D image encoder is replaced with a randomly initialized slice-wise Transformer. From the same canonical $224\times224\times112$ crop, the control uniformly samples 14 axial locations and forms a three-slice slab at each location, with boundary indices clamped to the volume. A shared 12-layer 2D Transformer independently maps each slab to a $14\times14$ token grid; no image-side interaction occurs across slabs. The resulting tokens are concatenated into the same $14\times14\times14$ interface consumed by the four-layer differential cross-attention decoder. The control retains the CT-RATE labels and reports, frozen Med-KEBERT with residual adapter, masked BCE and report-grounded alignment objectives, batch size 24, and the same physical preprocessing; its image/head learning rates are $2\times10^{-5}/10^{-4}$, weight decay is 0.02, and checkpoint selection uses CT-RATE validation AUC.

\emph{Optional weak attention guidance.} This auxiliary variant is not part of the default objective and is used only for the box-guidance ablation. For ReXGround boxes or lesion masks we impose constraint-style losses instead of dense voxel-wise attention BCE,
\begin{align}
\mathcal{L}_{\text{mass}}&=\max\Bigl(0,\tau-\textstyle\sum_v A_c(v)B_c(v)\Bigr),\\
\mathcal{L}_{\text{peak}}&=\max\Bigl(0,m+\max_{v\notin B_c}A_c(v)-\max_{v\in B_c}A_c(v)\Bigr),
\end{align}
where $B_c$ is a box or mask indicator for finding $c$. These inequalities encourage sufficient attention mass and the peak response to fall inside the annotated region without treating attention as a segmentation mask; classification updates the full model, whereas this loss updates only the cross-attention layers.

\subsection{Statistical analysis}\label{sec:m-stats}

For the chest diagnosis table (Supplementary Table~7), \modelname{}-HR and every baseline are bootstrapped over patients with 10,000 replicates (seed 2027); the difference to the runner-up in each dataset and metric is bootstrapped with shared patient resamples and Holm-corrected over the nine comparisons. Elsewhere, 95\% confidence intervals use 2,000 patient-cluster bootstrap replicates and preserve all scans from each sampled patient. Class-name grounding intervals use the same 2,000 replicates, resampled by patient (text and Figs.~\ref{fig:evidence}a and \ref{fig:ablation_evidence_map}d) or by scan (Supplementary Table~10; the two differ by at most 0.6 points). Per-reader proportions use exact Clopper--Pearson intervals; reader agreement (Fleiss' $\kappa$, Gwet's AC1) and ratios use the 2,000 patient-cluster replicates of the reader study. BIMCV-R intervals resample scans, and AMOS-MM, which has no patient key, resamples scans. Intervals are not given for the expected calibration error, because its percentile bootstrap is biased upward, nor for single training runs (ablations, decoder depth, report-loss weight) or the three-seed matched control (mean $\pm$ s.d.). Frozen-probe first-versus-second comparisons use 10,000 shared cluster-bootstrap replicates (seed 2027), preserve all scans from each sampled patient, and apply Holm correction separately to the four AUC, four AP, and four F1 tests; because the local Merlin release exposes study identifiers but no patient key, Merlin uses study-level resampling. Fig.~\ref{fig:diagnosis} compares \modelname{}-HR (or the abdominal model) with every public model on each dataset by the same paired bootstrap (10,000 replicates, seed 2027, restricted to scans scored by both models), Holm-corrected within each dataset and metric; INSPECT uses its 3,211 unique scans, and AMOS-MM, Merlin and AbdomenAtlas, which have no patient key, resample scans, studies and volumes. For BIMCV-R only per-finding results of the public models are available, so no paired test is reported there. Two-sided tests use the null-centered paired-bootstrap distribution. The box-hit comparison of the \modelname{}-HR map with the best public native map (Fig.~\ref{fig:evidence}a) uses a McNemar test adjusted for clustering of findings within patients on the 949 findings from 372 patients scored by both maps (234 against 54 discordant findings). The lesion fill-in comparison of \modelname{}-HR with COLIPRI (Fig.~\ref{fig:evidence}f) uses 2,000 paired patient-cluster bootstrap replicates; no replicate reached a difference of zero, so it is reported as $P<0.001$.

\backmatter

\bmhead{Data availability}
CT-RATE, RAD-ChestCT, INSPECT, BIMCV-R, AMOS-MM, STOIC, LIDC-IDRI, Merlin, AbdomenAtlas, and ReXGroundingCT are publicly available from their original publications \cite{hamamci2026generalist,draelos2020radchestct,huang2023inspect,chen2024bimcvr,amosmm2024,ji2022amos,revel2021stoic,armato2011lidc,blankemeier2026merlin,li2024abdomenatlas,baharoon2025rexgroundingct}. The independent clinical cohort is not publicly available because it contains patient data; de-identified data may be shared by the corresponding author on reasonable request, subject to approval by the institutional ethics committee and a data-use agreement.

\bmhead{Code availability}
The code for training and evaluating \modelname{}, including the evaluation protocols used in this study, is provided to reviewers with the submission and will be released in a public repository with the trained model weights upon publication.

\bmhead{Acknowledgements}
This work was supported by the National Key Research and Development Program of China under Grant 2024YFF0509600 and the National Natural Science Foundation of China under Grant 62422604. We thank kaiko.ai for its support.

\bmhead{Author contributions}
H.L. conceived the study, designed and implemented the method, performed the experiments and analyses, and wrote the manuscript. Z.Z. performed part of the experiments. M.L., K.C., and L.L. collected and processed the data. Y.Z., P.G., M.H., V.K., and A.P. read the cases of the double-blind reader study. Z.S., E.S., S.Z.S., and Z.H. contributed to the discussion of the method. M.R. supervised and coordinated the project. All authors reviewed and approved the manuscript.

\bmhead{Competing interests}
The authors declare no competing interests.

\bibliography{main}

\end{document}